\documentclass[10pt,twocolumn,letterpaper]{article}
\usepackage[pagenumbers]{cvpr}
\usepackage{graphicx}
\usepackage{amsmath,amssymb}
\usepackage{booktabs,array,colortbl}
\usepackage{multirow}
\usepackage{tabularx}
\usepackage{xcolor,microtype,balance}

\definecolor{oursbg}{HTML}{EFF5FA}
\definecolor{rrblue}{HTML}{215A80}
\definecolor{rrorange}{HTML}{9B471E}
\definecolor{rrgray}{HTML}{5A5A5A}
\newcommand{\rrpos}[1]{{\scriptsize\textcolor{rrblue}{#1}}}
\newcommand{\rrneg}[1]{{\scriptsize\textcolor{rrorange}{#1}}}
\newcommand{\rrneutral}[1]{{\scriptsize\textcolor{rrblue}{#1}}}

\makeatletter
\newcommand{\fullrowbg}{\rlap{\color{oursbg}%
  \rule[-\dp\@arstrutbox]{\linewidth}{\dimexpr\ht\@arstrutbox+\dp\@arstrutbox\relax}}}
\makeatother

\newcommand{\newresult}[1]{#1}
\let\latestresult\newresult
\newcommand{\roundresult}[1]{#1}

\renewcommand{\newresult}[1]{#1}

\newcommand{\methodrev}[1]{#1}

\usepackage[pagebackref,breaklinks,colorlinks,allcolors=rrblue]{hyperref}
\hypersetup{
  pdftitle={Self-Regulated Online Adaptation for End-to-End Driving},
  pdfauthor={Shiyu Fang, Yiming Cui, Qihang Huang, Zhan Chen, Zirui Li, Chengkai Xu, Yuhang Zhang, Yicheng Guo, Peng Hang, Chen Lv, Jian Sun}
}
\title{Self-Regulated Online Adaptation for End-to-End Driving}
\author{%
  Shiyu Fang\textsuperscript{1}, Yiming Cui\textsuperscript{1},
  Qihang Huang\textsuperscript{2}, Zhan Chen\textsuperscript{2},
  Zirui Li\textsuperscript{2}, Chengkai Xu\textsuperscript{1}\\
  Yuhang Zhang\textsuperscript{1}, Yicheng Guo\textsuperscript{1},
  Peng Hang\textsuperscript{1}, Chen Lv\textsuperscript{2},
  Jian Sun\textsuperscript{1}\\[3pt]
  \textsuperscript{1}Tongji University\qquad
  \textsuperscript{2}Nanyang Technological University%
}
\begin{document}
\maketitle
\raggedbottom
\begin{abstract}
Real-world driving presents an open-ended range of conditions that challenge the generalization of end-to-end driving models. Offline training can improve performance in targeted conditions, but cannot exhaust this diversity, while repeated condition-specific fine-tuning risks forgetting previously acquired capabilities. Online adaptation can exploit unlabeled deployment observations, but a self-supervised objective alone does not determine either the appropriate magnitude of a parameter update or whether that update should be committed. To address these challenges, this paper proposes \textit{Self-Regulated Online Adaptation}, which regulates optimizer-proposed updates through two complementary mechanisms. The \textit{feedback-calibrated update scaling} mechanism selects the update magnitude relative to the ordinary optimizer step using historical feedback, while the \textit{evidence-guided update commitment} mechanism determines whether to apply the candidate by considering historical trajectory-error increases and the resulting deviation in the current plan. We evaluate the proposed framework on eight nuScenes models and five NAVSIM planners under Gaussian camera noise, achieving mean recovery rates of 46.1\% in planning L2 and 6.4\% in PDMS, respectively. Further experiments under fog, snow, brightness, and GPS perturbations assess robustness to diverse distribution shifts. A Bench2Drive pilot further evaluates its effectiveness in interactive closed-loop driving using feedback from the policy's own execution.
\end{abstract}

\section{Introduction}
\label{sec:intro}

\begin{figure}[t]
\centering
\includegraphics[width=\columnwidth]{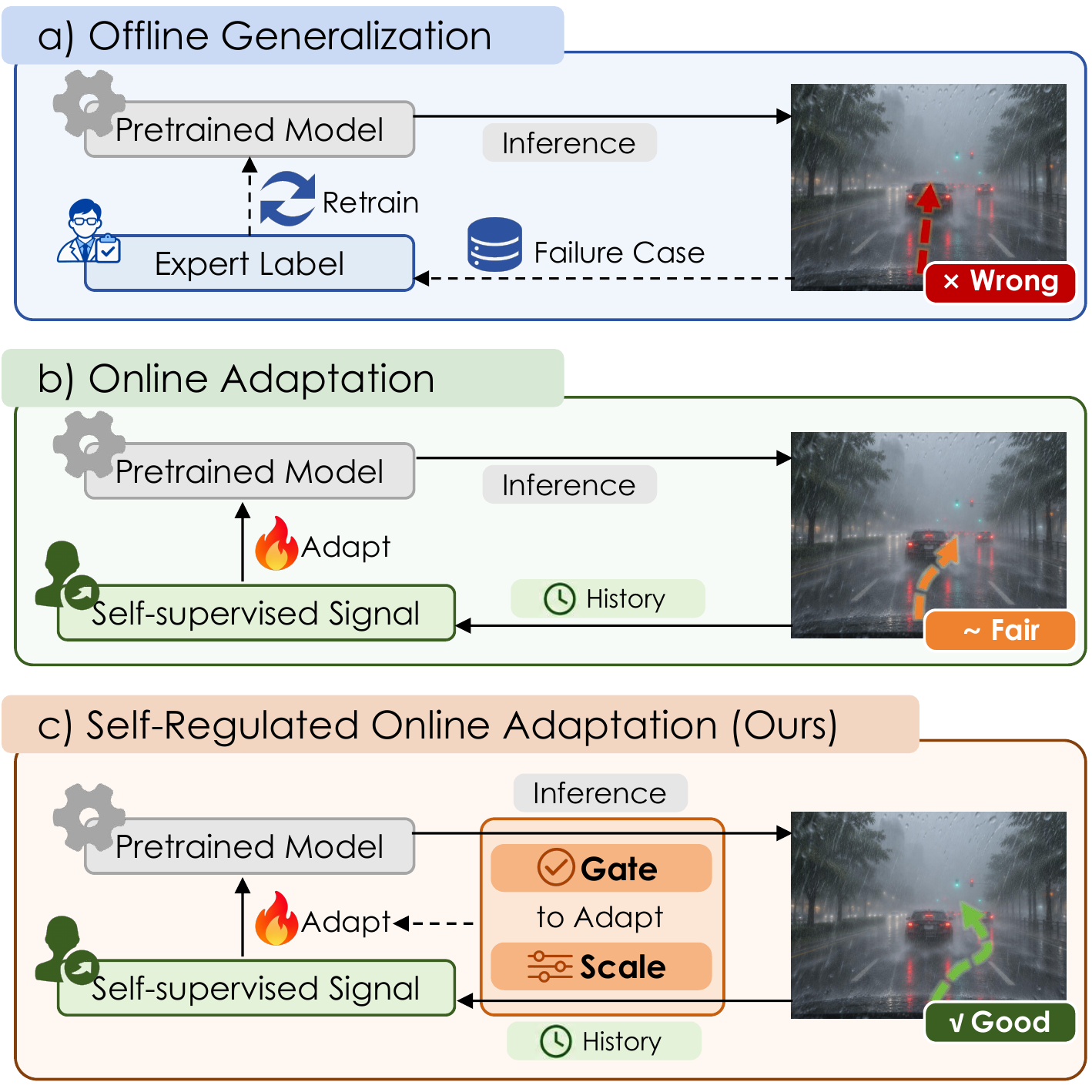}
\caption{\textbf{From offline feedback to self-regulated online adaptation.} (a) Encountered failures are collected and annotated for later retraining. (b) Online adaptation learns from deployment observations. (c) Our framework additionally regulates whether a proposed update takes effect and how much the model changes.}
\label{fig:motivation}
\end{figure}

End-to-end autonomous driving has emerged as a prominent paradigm that learns to map sensor observations to driving decisions within a unified framework~\cite{transfuser,uniad,diffusiondrive}. However, real-world driving environments are highly diverse and open-ended, with variations in weather, road topology, and traffic interactions that cannot be fully captured by finite training data. When exposed to conditions beyond the training distribution, these models may suffer substantial degradation in performance. Therefore, improving generalization to unseen driving conditions is essential for reliable end-to-end autonomous driving.

A conventional approach to improving generalization relies on offline training and iterative model updates~\cite{dagger}. As illustrated in Fig. 1(a), failures encountered during deployment are collected and annotated, followed by model retraining and subsequent redeployment. While this offline feedback loop can address previously observed failures, its benefits become available only after additional training and redeployment, preventing the deployed model from responding immediately to newly encountered conditions. Moreover, repeated fine-tuning on specific failure cases may compromise previously acquired capabilities~\cite{ewc}.

Unlike offline approaches, online adaptation enables a pretrained model to update its parameters directly from unlabeled observations collected during deployment~\cite{ttt,tent}. By exploiting self-supervised learning signals, the model can continuously adapt to changing conditions without requiring additional annotations or offline retraining. However, self-supervised optimization does not directly account for the quality of the resulting driving behavior. Blindly applying parameter updates may overfit recent observations, causing local improvements in the self-supervised objective to come at the expense of previously reliable planning behavior~\cite{cotta,sar}.

Applying online adaptation to end-to-end driving therefore raises two key challenges. First, 
\textit{determining an appropriate update magnitude}: while self-supervised optimization provides a direction for parameter adjustment, it does not indicate how far the model should move along that direction. Given the varying sensitivity of driving models to parameter changes, a fixed update magnitude may be insufficient for effective adaptation or induce excessive changes in planning behavior. Second, \textit{assessing whether an update should be committed}: even a candidate with a well-calibrated magnitude may degrade planning performance on previously encountered conditions. Since future planning outcomes are unavailable at the time of adaptation, improvements in the local self-supervised objective cannot directly establish whether the candidate is preferable to retaining the current model.

To address these challenges, we propose \textit{Self-Regulated Online Adaptation} (Fig.~1(c)), which introduces an update-regulation stage between self-supervised optimization and model execution. Rather than applying every optimizer step directly, the framework treats each proposed update as a candidate whose magnitude and commitment are determined using deployment feedback. This separates the generation of adaptation signals from the decision to modify the driving model.
On nuScenes, we evaluate robustness across driving architectures and visual and localization shifts, with component ablations and comparisons between adaptive and fixed update magnitudes. We further evaluate planning performance on NAVSIM and conduct a pilot study on Bench2Drive.
Our main contributions are:
\begin{itemize}
    \item \textbf{Feedback-calibrated update scaling.} We formulate update magnitude selection as an evaluation of candidate parameter updates relative to the ordinary optimizer step, using historical driving feedback without changing the proposed update direction.
    \item \textbf{Evidence-guided update commitment.}  We develop a complementary acceptance mechanism that evaluates the selected candidate against the unchanged model, jointly considering increases in historical trajectory errors and changes in the current plan.
    \item \textbf{Extensive evaluation of self-regulated adaptation.} We systematically assess update regulation across heterogeneous driving models and distribution shifts, with controlled component ablations, fixed-scale comparisons, and both non-reactive and interactive driving evaluations.
\end{itemize}

\section{Related Work}
\label{sec:related}

\subsection{Offline Generalization}

Offline generalization improves driving robustness before deployment by expanding training coverage or enhancing model representations. Data augmentation and diverse driving datasets broaden the coverage of appearance and scenario variations~\cite{autoaugment,randaugment,augmix,genad}, while multimodal fusion, structured scene representations, and predictive world models improve environmental understanding under diverse conditions~\cite{transfuser,uniad,bevformer,maskgwm,vista}. Despite their different designs, these approaches primarily improve pretrained models through offline learning.

Feedback-driven retraining provides another means of incorporating deployment experience. Newly encountered failures can be collected, annotated, and integrated into subsequent training, following data aggregation or expert-guided learning strategies~\cite{dagger,lbc,roach}. However, such improvements require additional training and redeployment, preventing the deployed model from immediately benefiting from newly collected observations.

\subsection{Online Adaptation}

Online adaptation updates pretrained models using unlabeled observations during deployment. Test-time training and entropy minimization provide representative self-supervised adaptation objectives~\cite{ttt,tttpp,tent}, while EATA and SAR improve update reliability through sample selection and optimization strategies~\cite{eata,sar}. 
Adaptive control of update magnitude has also been investigated. PALM adjusts layer-wise learning rates according to parameter sensitivity~\cite{palm}, while CONGA uses confidence and gradient information to schedule learning rates~\cite{conga}. Although these methods enable adaptive step-size control, their reliance on model uncertainty, parameter sensitivity, or optimization statistics does not directly reflect the effects of parameter changes on driving behavior.

Recent studies have explored online adaptation for end-to-end driving. Centaur introduces cluster entropy as a self-supervised objective and updates driving planners using preceding test-time observations~\cite{sima2025centaur}. Model-Based Policy Adaptation employs a pretrained trajectory adapter and value model to refine and select planning outputs during inference~\cite{mpa}. These studies extend test-time adaptation to driving, while the regulation of individual parameter updates based on their effects on driving behavior remains less explored.

\section{Problem Formulation}
\label{sec:problem}

\paragraph{Online adaptation.}
We consider a pretrained end-to-end driving model $F$ operating under a distribution shift. At time $t$, $x_{\leq t}$ denotes the current observation and available history, while $\theta_t$ contains the parameters selected for adaptation and $w$ contains the remaining frozen weights. \methodrev{An unlabeled adaptation objective $\mathcal{L}^{\mathrm{learn}}_t(\theta)$ is constructed from available observations and model outputs. An optimizer uses this objective to propose updated parameters:}

\begin{equation}
    \widetilde{\theta}_t
    =
    \operatorname{OptStep}\!\left(
        \theta_t,
        \left.
        \nabla_{\theta}\mathcal{L}^{\mathrm{learn}}_t(\theta)
        \right|_{\theta=\theta_t}
    \right).
    \label{eq:online-adaptation}
\end{equation}
\methodrev{Here, $\operatorname{OptStep}$ denotes one optimizer step, with its learning rate and internal state implicit. Direct application gives $\theta_t^+=\widetilde{\theta}_t$, where $\theta_t^+$ is the post-update parameter state. This ordinary update is the \emph{Fixed} reference.}

\paragraph{Self-regulated online adaptation.}
We formulate self-regulation as controlling the magnitude and commitment of the optimizer proposal. Let $d_t=\widetilde{\theta}_t-\theta_t$ denote the optimizer-proposed parameter update. A positive scale $\alpha_t$ adjusts its magnitude, and a binary decision $b_t\in\{0,1\}$ determines whether the scaled candidate is committed:
\begin{equation}
    \theta_t^+
    =
    \theta_t+b_t\alpha_t d_t.
    \label{eq:control}
\end{equation}
Setting $\alpha_t=b_t=1$ recovers direct application of the optimizer proposal, whereas $b_t=0$ retains the pre-update parameters. The selected state produces the planning output $\widehat{Y}_t=F(x_{\leq t};w,\theta_t^+)$. \methodrev{Both decisions are made before this plan is issued, using only feedback available by time $t$. Neither learning nor update selection accesses future trajectory annotations or evaluation scores.}

\section{Self-Regulated Online Adaptation}
\label{sec:method}

\begin{figure*}[t]
    \centering
    \includegraphics[width=0.96\textwidth]{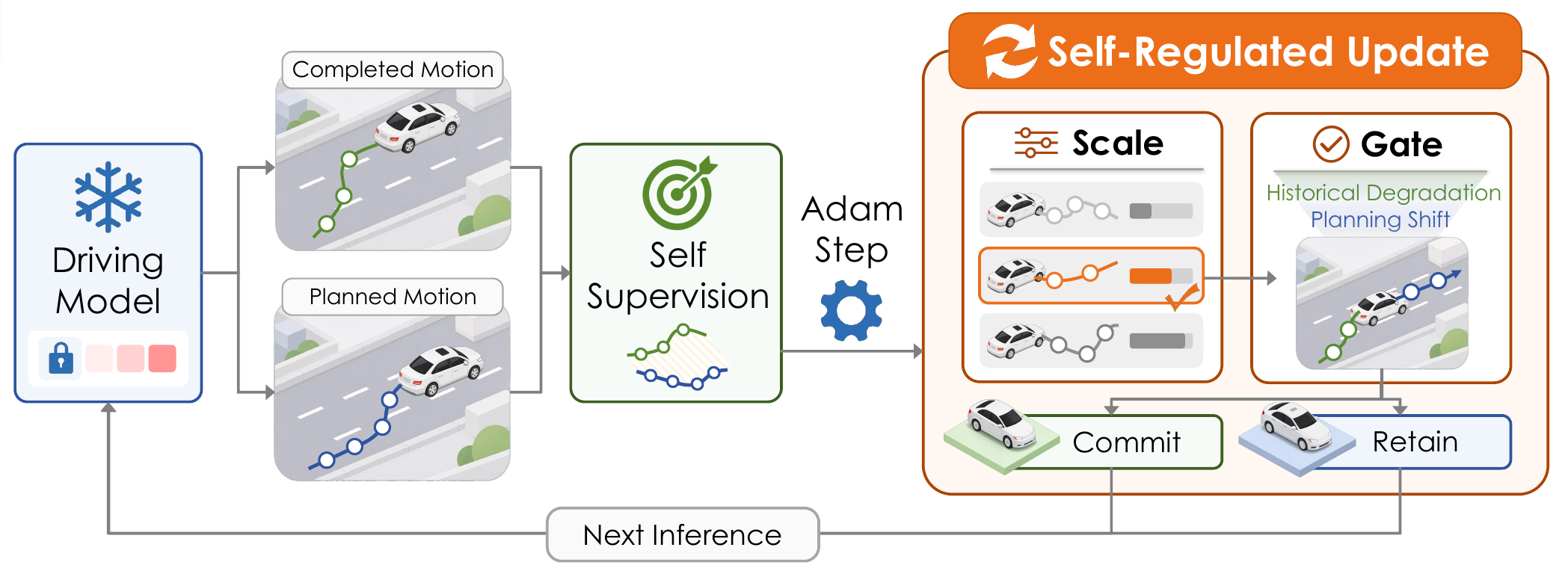}
    \caption{\textbf{Overview of self-regulated online adaptation.} Observed ego motion supplies self-supervision for an optimizer update proposal. Scale calibrates its magnitude using historical gains relative to the ordinary optimizer step. Gate compares the selected candidate with the pre-update model, combining historical trajectory-error increases with the change in the current plan.}
    \label{fig:pipeline}
\end{figure*}

\methodrev{Self-regulation makes two decisions about each optimizer proposal (Fig.~\ref{fig:pipeline}). \textbf{Scale} calibrates its magnitude against the ordinary optimizer step; \textbf{Gate} then decides whether to commit the scaled candidate or retain the pre-update model. We describe the motion-based instantiation below. Model-specific objectives, calibration criteria, and commitment rules are detailed in Appendix~B.\footnote{The supplement is not included in this preprint.}}

\subsection{Self-Supervised Update Proposal}
\label{sec:proposal}

\methodrev{Completed ego motion turns a historical planning context into a self-supervised training pair. We replay that context under the current parameters and compare its planned trajectory prefix with the displacement that has since been observed. The resulting residual is expressed directly in trajectory space, connecting the adaptation objective to the model’s planning output. Let $G_s$ map coordinates from the ego frame at time $s$ to a common reference frame, and let $\Pi_{xy}$ extract planar translation. Let $\mathcal H$ denote the finite set of native planning-time offsets, all positive and expressed in the same units as $s$ and $t$. Once the motion from $s$ to $s+k$ has been observed, its displacement in the frame at $s$ is}
\begin{equation}
    y_{s,k}^{\mathrm{obs}}
    =\Pi_{xy}(G_s^{-1}G_{s+k}),
    \qquad s+k\leq t.
    \label{eq:observed}
\end{equation}

\methodrev{Let $z_s$ denote the replayable inputs and state at planning origin $s$. We write $P(z_s;\theta)_k$ for the native trajectory output of $F$ at offset $k$, expressed in the ego frame at $s$; frozen weights $w$ are omitted for brevity. The completed offsets are $\mathcal{K}_s(t)=\{k\in\mathcal H:s+k\leq t\}$. For an origin with a nonempty completed prefix, the motion-consistency loss is}
\begin{equation}
    \mathcal{L}_{s,t}(\theta)
    =\frac{1}{|\mathcal{K}_s(t)|}
    \sum_{k\in\mathcal{K}_s(t)}
    \rho\!\left(P(z_s;\theta)_k-y_{s,k}^{\mathrm{obs}}\right),
    \label{eq:motionloss}
\end{equation}
where $\rho$ denotes the SmoothL1 loss. \methodrev{The historical inputs and replay conditions remain fixed, while the parameter-dependent planning output is recomputed.}

\methodrev{At step $t$, let $\mathcal{B}^{\mathrm{learn}}_t$ contain the completed motion samples selected for learning, with $s<t$ and $k\in\mathcal{K}_s(t)$ for each pair $(s,k)$. If this set is empty, no parameter update is proposed, and the pre-update model is retained for the current step. Otherwise, the learning objective is}
\begin{equation}
    \mathcal{L}^{\mathrm{learn}}_t(\theta)
    =
    \frac{1}{|\mathcal{B}^{\mathrm{learn}}_t|}
    \sum_{(s,k)\in\mathcal{B}^{\mathrm{learn}}_t}
    \rho\!\left(P(z_s;\theta)_k-y_{s,k}^{\mathrm{obs}}\right).
    \label{eq:learning-objective}
\end{equation}
\methodrev{The historical sampling configuration is specified in Appendix~B.}

\methodrev{The learning objective provides a gradient $g_t$ at the pre-update parameters $\theta_t$. One Adam step~\cite{adam}, with optimizer state $S_t$ and base learning rate $\eta_0$, produces}
\begin{equation}
\begin{aligned}
    g_t &= \left.\nabla_{\theta}\mathcal{L}^{\mathrm{learn}}_t(\theta)\right|_{\theta=\theta_t},\\
    (\widetilde{\theta}_t,\widetilde{S}_t)
        &=\operatorname{Adam}_{\eta_0}(\theta_t,S_t;g_t).
\end{aligned}
\label{eq:proposal}
\end{equation}
\methodrev{The resulting displacement $d_t=\widetilde{\theta}_t-\theta_t$ is a proposal: Scale and Gate determine its effect on the driving model before it is committed.}

\subsection{Feedback-Calibrated Update Scaling}
\label{sec:scale}

\methodrev{A fixed optimizer magnitude need not produce consistent gains across driving contexts. \textbf{Scale} compares positive rescalings of the same proposal while keeping its direction fixed:}
\begin{equation}
    \theta_t(\alpha)=\theta_t+\alpha d_t,
    \qquad \alpha\in\mathcal{A},
    \label{eq:candidates}
\end{equation}
\methodrev{Here, $\mathcal{A}$ is a finite set of positive scales containing $1$. The candidate at $\alpha=1$ is the ordinary optimizer proposal, \emph{Fixed}.} Candidates are alternatives constructed from the same pre-update state, not successive training steps; evaluating additional scales does not repeatedly advance the live optimizer state.

\methodrev{A \emph{historical probe} evaluates an update using a stored planning context and ego motion already observed by time $t$. For probe $i$, let $\theta^{(i)}$ be the pre-update parameters and $d^{(i)}$ the optimizer proposal. Its scoring loss at scale $\alpha$ is}
\begin{equation}
    \ell_i(\alpha)
    =
    \mathcal{L}^{\mathrm{score}}_i
    \bigl(\theta^{(i)}+\alpha d^{(i)}\bigr).
    \label{eq:probeloss}
\end{equation}
\methodrev{The scoring loss $\mathcal{L}^{\mathrm{score}}_i$ uses completed-motion residuals in the probe's evaluation context. Within a probe, the parameters before the update, the proposal, the context, and the observed motion remain fixed; only $\alpha$ varies.}

\methodrev{Both protocols provide losses $\ell_i(\alpha)$ for scale selection. In \emph{direct replay}, the current proposal is evaluated on completed historical contexts, so $\theta^{(i)}=\theta_t$ and $d^{(i)}=d_t$. Archived \emph{train–next replay} evaluates a past proposal on a subsequent transition, once that transition has been observed. This separates the motion used to construct the historical update from the motion used to assess it. The resulting scale preference calibrates the current proposal: historical updates provide evidence about update magnitude, while the live gradient determines the current direction.}

For each candidate scale, we measure its relative improvement over the ordinary optimizer step on probe $i$ and aggregate the gains across probes:
\begin{equation}
\begin{aligned}
    r_i(\alpha)
        &=\frac{\ell_i(1)-\ell_i(\alpha)}
                {\max\{|\ell_i(1)|,\epsilon\}},\\
    R(\alpha)
        &=\operatorname{mean}_i r_i(\alpha)
          -\lambda\operatorname{Std}_i r_i(\alpha).
\end{aligned}
\label{eq:rank}
\end{equation}
Here $\epsilon>0$ stabilizes normalization and $\lambda\geq0$ controls the penalty on variation across probes. Since $r_i(1)=0$, the Fixed reference gives $R(1)=0$. \methodrev{Per-probe normalization compares improvements relative to each context's error scale, preventing large absolute residuals from dominating the ranking solely through their magnitude. The dispersion penalty additionally favors gains distributed across the available probes. Within each probe, the Fixed reference is the unscaled proposal from that probe's own pre-update state.}

\methodrev{The aggregate score does not bound deterioration at each probe. We therefore admit scales other than $\alpha=1$ only if $R(\alpha)>0$, their aggregate gain meets a minimum, and individual-probe deterioration stays within a prescribed tolerance, all relative to Fixed. Let $\mathcal{A}^{\mathrm{adm}}_t$ denote this admissible set.}
The selected scale is
\begin{equation}
    \alpha_t=
    \begin{cases}
        \displaystyle\arg\max_{\alpha\in\mathcal{A}^{\mathrm{adm}}_t}R(\alpha),
            & \mathcal{A}^{\mathrm{adm}}_t\neq\varnothing,\\
        1, & \text{otherwise}.
    \end{cases}
    \label{eq:selectscale}
\end{equation}
If calibration history is insufficient or no candidate satisfies the admissibility conditions, we retain the ordinary optimizer magnitude, $\alpha_t=1$. The selected multiplier is applied to the current optimizer proposal to form $\theta_t^c=\theta_t+\alpha_t d_t$. This candidate is passed to Gate for comparison with the pre-update model. The candidate scale set and admissibility thresholds are specified in Appendix~B.3.

\subsection{Evidence-Guided Update Commitment}
\label{sec:trigger}

\methodrev{Scale compares update magnitudes against Fixed, not against leaving the model unchanged. \textbf{Gate} makes this second comparison using historical trajectory errors together with the candidate's effect on the current plan.}

\methodrev{Let $\mathcal S_t^G$ denote the set of historical planning origins selected for Gate evaluation, with $N_t^G=|\mathcal S_t^G|$. Until this collection is available, we set $\mathcal{S}_t^G=\varnothing$. Each selected origin has a nonempty set $\mathcal{J}_j\subseteq\mathcal{K}_{s_j}(t)$ of completed trajectory points. Its geometric trajectory error is}
\begin{equation}
    E_j(\theta)=\frac{1}{|\mathcal{J}_j|}
        \sum_{k\in\mathcal{J}_j}
        \left\|P(z_{s_j};\theta)_k-y_{s_j,k}^{\mathrm{obs}}\right\|_2.
    \label{eq:gateerror}
\end{equation}
\methodrev{Each context is replayed under the current candidate $\theta_t^c$ and the current pre-update parameters $\theta_t$, using identical inputs and observed motion. Gate therefore evaluates the current update even when Scale is calibrated using archived proposals. The two stages may reuse historical observations, but compare different parameter states and references. With absolute and relative error tolerances $\tau_{\mathrm{abs}}$ and $\tau_{\mathrm{rel}}$, we define $\tau_j=\max\{\tau_{\mathrm{abs}},\tau_{\mathrm{rel}}E_j(\theta_t)\}$ and}
\begin{equation}
    h_j=
    \begin{cases}
        1, & E_j(\theta_t^c)-E_j(\theta_t)>\tau_j,\\
        0, & \text{otherwise}.
    \end{cases}
    \label{eq:harm}
\end{equation}
\methodrev{Here, $h_j=1$ indicates material deterioration at origin $s_j$. Unlike the SmoothL1 learning loss, $E_j$ is a distance, so its absolute tolerance is expressed in meters. Historical-context selection and evaluation horizons are specified in Appendix~B.3.}

Gate also measures the change that the candidate induces in the current plan. Let $z_t$ denote the current planning context. The maximum pointwise trajectory deviation between the candidate and pre-update planned trajectories is
\begin{equation}
    \methodrev{\Delta_t=\max_{k\in\mathcal H}
        \left\|P(z_t;\theta_t^c)_k-P(z_t;\theta_t)_k\right\|_2.
    }
    \label{eq:outputchange}
\end{equation}
\methodrev{The maximum captures localized changes along the trajectory. Computed from the same current context, $\Delta_t$ measures the candidate's immediate planning effect rather than its error. Gate therefore combines this deviation with historical deterioration instead of rejecting large corrections alone.}

\methodrev{A large change in the current plan may be a necessary correction rather than an undesirable update. Gate therefore does not reject candidates based on trajectory deviation alone. It combines the magnitude of the current behavioral change with agreement across completed historical contexts, targeting updates that are both consequential for the current plan and consistently unfavorable on the available feedback:}
\begin{equation}
    b_t=
    \begin{cases}
        0, & \begin{aligned}[t]
            &N_t^G>0,\quad \Delta_t\geq\tau_{\mathrm{shift}},\\
            &\text{and }h_j=1,\quad \forall j=1,\ldots,N_t^G,
        \end{aligned}\\
        1, & \text{otherwise}.
    \end{cases}
    \label{eq:gate}
\end{equation}
\methodrev{Here, $\tau_{\mathrm{shift}}$ is the threshold for a material change in the current plan. If the required history is unavailable, $N_t^G=0$ and Gate defaults to $b_t=1$. The thresholds and historical-context selection are detailed in Appendix~B.3.}

Finally, when $b_t=1$, the candidate parameters $\theta_t^c$ and the provisional Adam state $\widetilde{S}_t$ are installed. When $b_t=0$, the pre-update parameters $\theta_t$ and optimizer state $S_t$ are retained. The parameter update is scaled by $\alpha_t$, while the provisional optimizer state remains the state produced by the original Adam proposal. \methodrev{The native trajectory returned for observation $t$ is the one associated with the selected parameter state.}

\section{Experiments}
\label{sec:experiments}

\subsection{Experimental Setup}
\label{sec:setup}

We evaluate self-regulated online adaptation on nuScenes~\cite{nuscenes}, NAVSIM~\cite{navsim}, and Bench2Drive~\cite{bench2drive}. Gaussian camera noise is the primary distribution shift~\cite{imagenetc}, while fog, snow, brightness, and GPS perturbations assess robustness to visual and localization changes. We report planning L2 and ego-box collision rate (BoxCol) on nuScenes, PDMS on NAVSIM, and Driving Score (DS), success rate (SR), and collision-involved routes (Col) on Bench2Drive. Recovery rate (RR) measures the fraction of corruption-induced performance degradation restored by adaptation; metric definitions are provided in Appendix~A.2. Experiments are conducted on NVIDIA A800 GPUs. Model-specific adaptation configurations, parameter scopes, and evaluation protocols are detailed in Appendix~B.

\begin{table}[tbp]
\centering\footnotesize
\captionsetup{width=\columnwidth}
\caption{\textbf{Results on nuScenes under Gaussian noise.} Clean and Noisy are fixed reference scores; parentheses report reference-normalized recovery.}
\label{tab:nusc}
\setlength{\tabcolsep}{1.1pt}
\renewcommand{\arraystretch}{1.10}
\begin{tabular*}{\columnwidth}{@{\extracolsep{\fill}}lrr>{\columncolor{oursbg}}rrr>{\columncolor{oursbg}}r@{}}
\toprule
 & \multicolumn{3}{c}{L2 (m) $\downarrow$} & \multicolumn{3}{c}{BoxCol (\%) $\downarrow$} \\
\cmidrule(lr){2-4}\cmidrule(l){5-7}
Backbone & Clean & Noisy & \textbf{Ours} & Clean & Noisy & \textbf{Ours} \\
\midrule
UniAD~\cite{uniad} & 0.94 & 1.38 & 1.26\,\rrpos{(26.1\%)} & 0.29 & 0.95 & 0.81\,\rrpos{(19.8\%)} \\
ST-P3~\cite{stp3} & 3.27 & 5.28 & 3.94\,\rrpos{(66.5\%)} & 1.52 & 5.25 & 4.10\,\rrpos{(30.9\%)} \\
SparseDrive~\cite{sparsedrive} & 0.60 & 0.78 & 0.71\,\rrpos{(41.8\%)} & 0.10 & 0.42 & 0.32\,\rrpos{(31.5\%)} \\
DistillDrive~\cite{distilldrive} & 0.58 & 0.80 & 0.72\,\rrpos{(32.2\%)} & 0.07 & 0.31 & 0.28\,\rrpos{(10.9\%)} \\
DiffusionDrive~\cite{diffusiondrive} & 0.57 & 0.77 & 0.74\,\rrpos{(17.4\%)} & 0.08 & 0.33 & 0.33\,\rrpos{(0.9\%)} \\
Impromptu-VLA~\cite{impromptu} & 0.31 & 0.31 & 0.31\,\rrpos{(56.9\%)} & 0.08 & 0.11 & 0.11\,\rrpos{(17.1\%)} \\
CoIRL-AD~\cite{coirl} & 0.62 & 0.65 & 0.62\,\rrpos{(90.7\%)} & 0.17 & 0.24 & 0.24\,\rrpos{(3.0\%)} \\
UniDriveVLA~\cite{unidrivevla} & 0.70 & 0.79 & 0.76\,\rrpos{(37.6\%)} & 0.22 & 0.24 & 0.24\,\rrpos{(28.8\%)} \\
\midrule
\rowcolor{oursbg}\fullrowbg \textbf{Mean RR (\%)} &  &  & \textbf{(46.1\%)} &  &  & \textbf{(17.9\%)} \\
\bottomrule
\end{tabular*}
\end{table}

\begin{table}[t]
\centering\footnotesize
\captionsetup{width=\columnwidth}
\caption{\textbf{Results on NAVSIM under Gaussian noise.} Safety columns report changes from Noisy in percentage points.}
\label{tab:navsim}
\setlength{\tabcolsep}{0.7pt}
\renewcommand{\arraystretch}{1.10}
\begin{tabular*}{\columnwidth}{@{\extracolsep{\fill}}lcccrr>{\columncolor{oursbg}}l@{}}
\toprule
 & \multicolumn{3}{c}{$\Delta$ vs. Noisy} & \multicolumn{3}{c}{PDMS $\uparrow$} \\
\cmidrule(lr){2-4}\cmidrule(l){5-7}
Backbone & NC $\uparrow$ & DAC $\uparrow$ & TTC $\uparrow$ & Clean & Noisy & \textbf{Ours} \\
\midrule
DiffusionDrive~\cite{diffusiondrive} & +0.18 & +0.68 & +0.64 & 88.08 & 77.86 & 78.65\,\rrpos{(7.7\%)} \\
WoTE~\cite{wote} & +0.21 & +0.36 & +0.11 & 88.32 & 79.78 & \newresult{80.16\,\rrpos{(4.5\%)}} \\
GoalFlow~\cite{goalflow} & +0.10 & -0.06 & +0.25 & 91.40 & 88.10 & 88.42\,\rrpos{(9.9\%)} \\
MeanFuser~\cite{meanfuser} & +0.52 & +0.30 & +0.68 & 89.02 & 75.53 & \newresult{76.24\,\rrpos{(5.3\%)}} \\
TransFuser~\cite{transfuser} & +0.60 & +0.15 & +0.43 & 83.39 & 71.55 & \newresult{72.12\,\rrpos{(4.8\%)}} \\
\midrule
\rowcolor{oursbg}\multicolumn{6}{@{}l}{\fullrowbg \textbf{Mean RR (\%)}} & \textbf{(6.4\%)} \\
\bottomrule
\end{tabular*}

\end{table}

\subsection{Generalization Across Driving Benchmarks}
\label{sec:nuscresults}


\paragraph{nuScenes.}
Table~\ref{tab:nusc} reports the results under Gaussian camera noise, comparing clean performance, corrupted performance without adaptation, and performance after applying our method. The proposed framework achieves mean recovery rates of 46.1\% in planning L2 and 17.9\% in BoxCol across eight driving models. These improvements span integrated perception--planning frameworks such as UniAD, diffusion-based planners such as DiffusionDrive, and vision--language--action (VLA) models such as Impromptu-VLA. The results suggest that the proposed update regulation is applicable across substantially different end-to-end driving paradigms, despite variations in their planning architectures and pretrained representations.


\paragraph{NAVSIM.}
Improvements in trajectory-level metrics do not necessarily translate into better overall driving performance. We therefore further evaluate the proposed framework on NAVSIM, a simulation benchmark that assesses planning quality through PDMS, incorporating progress, safety, and driving-quality criteria. Adaptation uses only the observed history within each sample, and parameters are reset between independent samples. This setting tests whether update regulation remains useful with a short local history rather than a continuous deployment stream. As reported in Table~\ref{tab:navsim}, all five evaluated planners achieve positive PDMS recovery, with a mean recovery rate of 6.4\%. Although the improvement varies across planners, the consistent positive recovery indicates that the benefits extend beyond reducing trajectory errors and are also reflected in a broader evaluation of planning performance. This provides complementary evidence of the effectiveness of self-regulated adaptation under a different planning evaluation protocol.

\begin{figure*}[t]
\centering
\includegraphics[width=\textwidth]{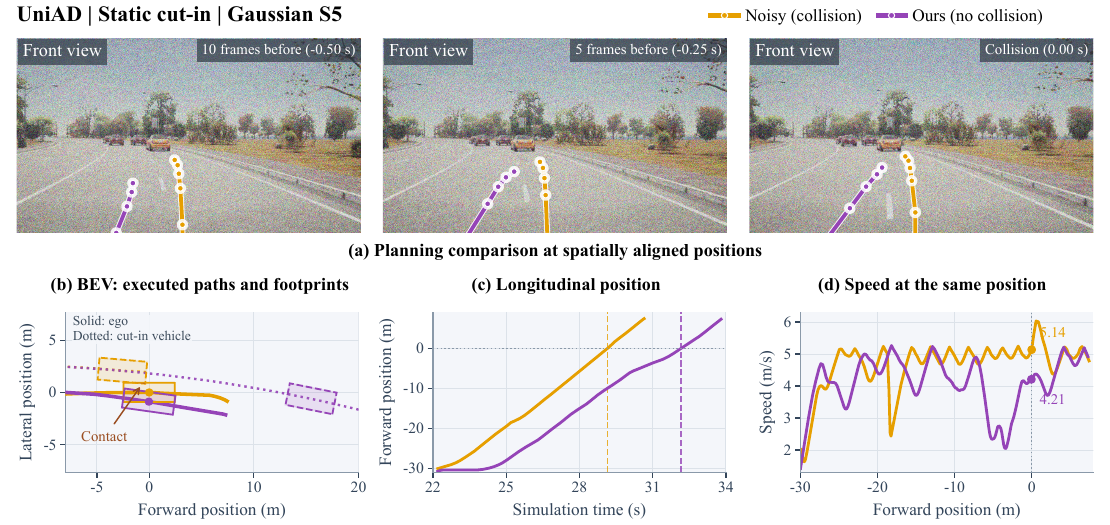}
\caption{\textbf{Closed-loop UniAD example on Bench2Drive under Gaussian camera noise.}
(a) Plans from independent Noisy and Ours runs at nearby ego positions, projected onto the Noisy front-camera views. (b) Executed paths and vehicle footprints in a shared coordinate frame. (c) Longitudinal position over time. (d) Speed compared at the same longitudinal position. }
\label{fig:b2d-case}
\end{figure*}

\paragraph{Bench2Drive.}
Closed-loop driving tests a feedback loop that recorded logs cannot capture: an adapted plan changes the vehicle's motion and therefore the history available for subsequent updates. Adaptation feedback is constructed from the policy's realized motion, while simulator collision labels and route scores are reserved for evaluation. We evaluate this setting on ten predefined Bench2Drive development routes for each of three backbones. As shown in Table~\ref{tab:b2d-main}, DriveTransformer and UniAD-Base improve Driving Score and reduce collision-involved routes. TCP-traj further improves all three reported measures, increasing SR from 10\% to 30\% while reducing Col from 80\% to 50\%. Mean DS recovery reaches 85.2\% on this pilot, numerically higher than the mean L2 and PDMS recovery on nuScenes and NAVSIM under their respective recovery definitions. These results highlight the potential for substantial recovery in interactive closed-loop driving, where adaptation uses feedback from the policy's own execution rather than a recorded future. The route-level protocol and results are provided in Appendix~F.

Figure~\ref{fig:b2d-case} examines how the planning changes appear in a closed-loop cut-in interaction. Relative to the unadapted run, the adapted UniAD follows a laterally shifted path and reaches the encounter region later. Its speed is also lower when compared at the same longitudinal position. Together, the path and timing differences are associated with separated vehicle footprints in the adapted run, whereas the unadapted run makes contact. The example connects changes in the predicted plans to the policy's executed behavior, complementing the route-level results.

\begin{table}[tp]
\centering\footnotesize
\captionsetup{width=\columnwidth}
\caption{\textbf{Closed-loop results on Bench2Drive (DEV10).} DS, SR, and Col denote Driving Score, success rate, and collision-involved route rate, respectively.}
\label{tab:b2d-main}
\setlength{\tabcolsep}{2pt}
\renewcommand{\arraystretch}{1.05}
\begin{tabularx}{\columnwidth}{@{}Xlrr>{\columncolor{white}[\tabcolsep][0pt]}r@{}}
\toprule
Backbone & Setting & DS $\uparrow$ & SR (\%) $\uparrow$ & Col (\%) $\downarrow$ \\
\midrule
 & Clean & 55.34 & 30 & 50 \\
 & Noisy & 34.75 & 20 & 80 \\
\rowcolor{oursbg}
\cellcolor{white}\multirow[c]{-3}{*}{DriveTransformer~\cite{drivetransformer}} & Ours & 43.22\,\rrpos{(41.2\%)} & 20\,\rrpos{(0.0\%)} & 70\,\rrpos{(33.3\%)} \\
\midrule
 & Clean & 52.29 & 30 & 30 \\
 & Noisy & 44.43 & 20 & 80 \\
\rowcolor{oursbg}
\cellcolor{white}\multirow[c]{-3}{*}{UniAD-Base~\cite{uniad}} & Ours & 51.81\,\rrpos{(93.9\%)} & 20\,\rrpos{(0.0\%)} & 70\,\rrpos{(20.0\%)} \\
\midrule
 & Clean & 54.56 & 20 & 60 \\
 & Noisy & 48.76 & 10 & 80 \\
\rowcolor{oursbg}
\cellcolor{white}\multirow[c]{-3}{*}{TCP-traj~\cite{tcp}} & Ours & 55.76\,\rrpos{(120.6\%)} & 30\,\rrpos{(200.0\%)} & 50\,\rrpos{(150.0\%)} \\
\midrule
\rowcolor{oursbg}\multicolumn{2}{@{}l}{\textbf{Mean RR (\%)}} & \textbf{(85.2\%)} & \textbf{(66.7\%)} & \textbf{(67.8\%)} \\
\bottomrule
\end{tabularx}
\end{table}

\subsection{Robustness Across Disturbances}
\label{sec:stress}

\begin{table*}[tp]
\centering\footnotesize
\caption{\textbf{Results under visual and localization disturbances.} Fog, Snow, and Brightness denote visual corruptions, while GPS denotes localization perturbation with $\sigma=0.25$\,m per axis.}
\label{tab:weather}\label{tab:physical-main}
\setlength{\tabcolsep}{1.8pt}
\renewcommand{\arraystretch}{1.10}
\begin{tabular*}{\textwidth}{@{\extracolsep{\fill}}lrrrrrrrr@{}}
\toprule
Backbone & \multicolumn{2}{c}{Fog} & \multicolumn{2}{c}{Snow} & \multicolumn{2}{c}{Brightness} & \multicolumn{2}{c}{GPS} \\
\cmidrule(lr){2-3}\cmidrule(lr){4-5}\cmidrule(lr){6-7}\cmidrule(l){8-9}
 & L2 & BoxCol & L2 & BoxCol & L2 & BoxCol & L2 & BoxCol \\
\midrule
UniAD~\cite{uniad} & 0.99\,\rrpos{(48.5\%)} & 0.27\,\rrpos{(100.0\%)} & 1.12\,\rrpos{(25.0\%)} & 0.92\,\rrpos{(5.6\%)} & \roundresult{0.95\,\rrpos{(64.8\%)}} & \roundresult{0.36\,\rrpos{(15.0\%)}} & \roundresult{0.97\,\rrpos{(4.7\%)}} & \roundresult{0.27\,\rrpos{(50.0\%)}} \\
ST-P3~\cite{stp3} & \newresult{3.47\,\rrpos{(57.9\%)}} & \newresult{1.75\,\rrpos{(29.8\%)}} & 4.94\,\rrpos{(52.5\%)} & 5.59\,\rrpos{(30.7\%)} & \roundresult{3.76\,\rrpos{(36.3\%)}} & \roundresult{2.38\,\rrpos{(4.6\%)}} & \roundresult{3.30\,\rrpos{(1.5\%)}} & \roundresult{1.59\,\rrpos{(9.1\%)}} \\
SparseDrive~\cite{sparsedrive} & 0.60\,\rrpos{(98.5\%)} & 0.11\,\rrpos{(36.4\%)} & 0.79\,\rrpos{(45.9\%)} & 0.45\,\rrpos{(1.2\%)} & \roundresult{0.60\,\rrpos{(99.8\%)}} & \roundresult{0.10\,\rrpos{(78.6\%)}} & 0.76\,\rrpos{(3.1\%)} & 0.22\,\rrpos{(5.9\%)} \\
DistillDrive~\cite{distilldrive} & 0.58\,\rrpos{(80.3\%)} & 0.13\,\rrpos{(30.2\%)} & 0.82\,\rrpos{(52.4\%)} & 0.27\,\rrpos{(3.8\%)} & \roundresult{0.60\,\rrpos{(15.9\%)}} & \roundresult{0.11\,\rrpos{(8.7\%)}} & 0.70\,\rrpos{(4.6\%)} & 0.20\,\rrpos{(17.0\%)} \\
DiffusionDrive~\cite{diffusiondrive} & \newresult{0.61\,\rrpos{(17.6\%)}} & \newresult{0.10\,\rrpos{(9.4\%)}} & \newresult{0.87\,\rrpos{(32.2\%)}} & \newresult{0.53\,\rrpos{(12.5\%)}} & \roundresult{0.59\,\rrpos{(23.5\%)}} & \roundresult{0.09\,\rrpos{(9.1\%)}} & \roundresult{0.67\,\rrpos{(1.4\%)}} & \roundresult{0.09\,\rrpos{(6.7\%)}} \\
Impromptu-VLA~\cite{impromptu} & \latestresult{0.31\,\rrpos{(35.9\%)}} & \latestresult{0.11\,\rrpos{(4.8\%)}} & 0.31\,\rrpos{(45.4\%)} & 0.12\,\rrpos{(1.1\%)} & \roundresult{0.31\,\rrpos{(259.6\%)}} & \roundresult{0.09\,\rrpos{(11.8\%)}} & 0.32\,\rrpos{(16.9\%)} & 0.10\,\rrpos{(46.8\%)} \\
CoIRL-AD~\cite{coirl} & \roundresult{0.61\,\rrpos{(145.5\%)}} & \roundresult{0.34\,\rrpos{(4.8\%)}} & \roundresult{0.62\,\rrpos{(100.0\%)}} & \roundresult{0.52\,\rrpos{(2.4\%)}} & \roundresult{0.63\,\rrpos{(84.6\%)}} & \roundresult{0.25\,\rrpos{(3.2\%)}} & \roundresult{0.61\,\rrpos{(1.6\%)}} & \roundresult{0.16\,\rrpos{(4.6\%)}} \\
UniDriveVLA~\cite{unidrivevla} & \roundresult{0.69\,\rrpos{(187.0\%)}} & \roundresult{0.23\,\rrpos{(21.2\%)}} & \roundresult{0.75\,\rrpos{(23.8\%)}} & \roundresult{0.24\,\rrpos{(13.7\%)}} & \roundresult{0.68\,\rrpos{(457.2\%)}} & \roundresult{0.22\,\rrpos{(83.3\%)}} & \roundresult{0.89\,\rrpos{(22.3\%)}} & \roundresult{0.39\,\rrpos{(5.0\%)}} \\
\midrule
\rowcolor{oursbg}Mean RR (\%) & \roundresult{\textbf{(83.9\%)}} & \roundresult{\textbf{(29.6\%)}} & \roundresult{\textbf{(47.2\%)}} & \roundresult{\textbf{(8.9\%)}} & \roundresult{\textbf{(130.2\%)}} & \roundresult{\textbf{(26.8\%)}} & \roundresult{\textbf{(7.8\%)}} & \roundresult{\textbf{(20.1\%)}} \\
\bottomrule
\end{tabular*}
\end{table*}

\paragraph{Visual disturbances.}
We next examine whether the framework remains useful when visual degradation takes forms other than additive noise. Fog reduces visibility, snow introduces occlusion, and brightness changes alter illumination. Across these conditions, Table~\ref{tab:weather} shows reductions in planning error accompanied by lower mean BoxCol. The mean recovery rates are 83.9\% in L2 and 29.6\% in BoxCol under fog, 47.2\% and 8.9\% under snow, and 130.2\% and 26.8\% under brightness, respectively. These results show that the proposed update regulation extends beyond additive Gaussian noise to changes in visibility, occlusion, and illumination. Model-specific settings are provided in Appendix~E.1.

\paragraph{Localization disturbances.}
Because the controller relies on observed ego motion, localization errors can affect the feedback used to evaluate an update, not just the planner's inputs. We test this case by perturbing GPS positions while keeping camera images clean. Table~\ref{tab:weather} reports mean recovery rates of 7.8\% in L2 and 20.1\% in BoxCol. This extends the evaluation from corrupted visual observations to imperfect adaptation feedback.

\begin{figure*}[t]
\centering
\includegraphics[width=\textwidth]{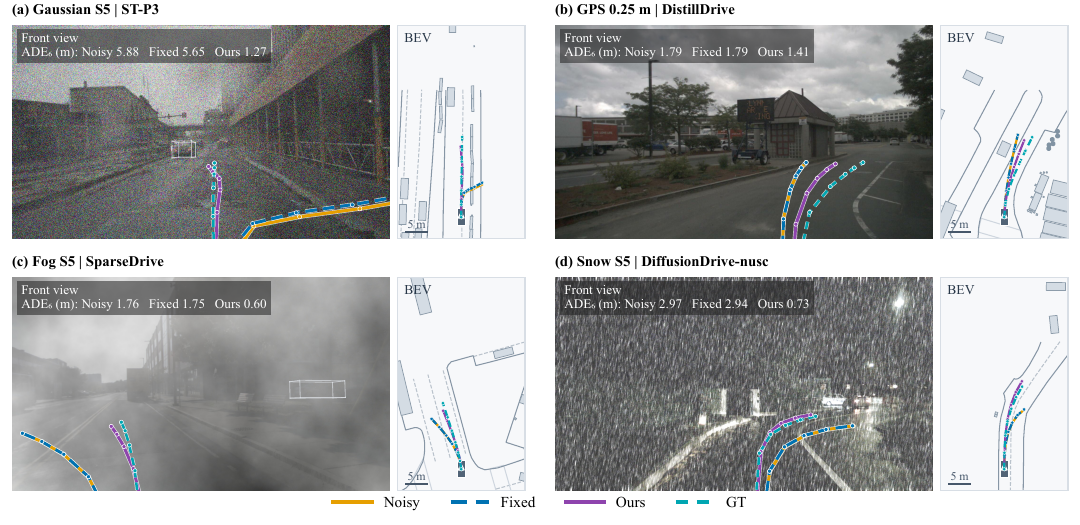}
\caption{\textbf{Qualitative planning results under distribution shifts.} Front-camera and BEV views show representative planned trajectories under (a) Gaussian noise, (b) GPS perturbations, (c) fog, and (d) snow. Noisy, Fixed, and Ours denote the unadapted, ordinary optimizer update, and self-regulated update, respectively; GT denotes the recorded reference trajectory.}
\label{fig:qualitative}
\end{figure*}

Figure~\ref{fig:qualitative} relates update regulation to changes in trajectory geometry. In the Gaussian-noise example, ST-P3 predicts a spurious rightward turn that fixed-step adaptation largely preserves. Our method corrects this geometry and reduces the six-point displacement error from 5.65 to 1.27m relative to Fixed. This example illustrates why obtaining a self-supervised update is not sufficient by itself: its effect on the final plan also depends on how the update is regulated. The GPS, fog, and snow panels show corresponding corrections under other disturbances.

\subsection{Ablation Studies and Method Comparisons}
\label{sec:ablation}

\paragraph{Scale and Gate ablation.}
Table~\ref{tab:ablation} isolates the contributions of Scale and Gate under a shared adaptation objective, parameter scope, optimizer, and base learning rate. Gate provides a larger L2 recovery gain than Scale, whereas Scale achieves a higher BoxCol recovery when applied individually. Combining the two mechanisms yields the highest recovery rates on both metrics, indicating that regulating update magnitude and commitment addresses complementary aspects of online adaptation. Complete backbone-wise component studies are provided in supplementary Table~S2.

\begin{table}[tbp]
\centering\footnotesize
\captionsetup{width=\columnwidth}
\caption{\textbf{Scale and Gate ablation on Impromptu-VLA}~\cite{impromptu}. Fixed denotes the ordinary optimizer update; +Scale and +Gate enable the corresponding mechanism individually.}
\label{tab:ablation}
\setlength{\tabcolsep}{0.7pt}
\renewcommand{\arraystretch}{1.10}
\begin{tabular*}{\columnwidth}{@{\extracolsep{\fill}}lrrrrrrrr@{}}
\toprule
 & \multicolumn{4}{c}{\textbf{L2 (m)} $\downarrow$} & \multicolumn{4}{c}{\textbf{BoxCol (\%)} $\downarrow$} \\
\cmidrule(lr){2-5}\cmidrule(l){6-9}
Update & 1s & 2s & 3s & Avg. & 1s & 2s & 3s & Avg. \\
\midrule
Fixed & 0.12 & 0.27 & 0.53 & 0.31\,\rrpos{(2.0\%)} & 0.00 & 0.06 & 0.30 & 0.12\,\rrneg{(-11.8\%)} \\
+ Gate & 0.12 & 0.27 & 0.53 & 0.31\,\rrpos{(27.9\%)} & 0.00 & 0.05 & 0.28 & 0.11\,\rrpos{(11.8\%)} \\
+ Scale & 0.13 & 0.27 & 0.53 & 0.31\,\rrpos{(14.3\%)} & 0.00 & 0.06 & 0.27 & 0.11\,\rrpos{(15.8\%)} \\
\midrule
\rowcolor{oursbg}
\fullrowbg \textbf{Scale + Gate} & 0.13 & 0.27 & 0.52 & \textbf{0.31\,\rrpos{(56.9\%)}} & 0.00 & 0.06 & 0.26 & \textbf{0.11\,\rrpos{(17.1\%)}} \\
\bottomrule
\end{tabular*}
\end{table}

\paragraph{Dynamic versus fixed scaling.}
A larger fixed step is a simple alternative explanation for the benefit of Scale. To examine this possibility, Table~\ref{tab:alpha-main} compares dynamic scaling with constant multipliers while disabling Gate and retaining the same proposal construction. Increasing the fixed multiplier improves both metrics initially, but their best-performing magnitudes differ: $\alpha=32$ achieves the lowest L2, whereas $\alpha=64$ yields the lowest BoxCol among fixed settings. Dynamic scaling achieves the lowest mean values on both, suggesting that observation-dependent magnitude selection provides benefits beyond uniformly increasing the update throughout deployment.

\begin{table}[tbp]
\centering\footnotesize

\captionsetup{width=\columnwidth}
\caption{\textbf{Dynamic versus fixed update magnitudes on SparseDrive.} Metrics use 1/2/3\,s endpoints. Gate is disabled; the optimizer and proposal construction are shared.}
\label{tab:alpha-main}
\setlength{\tabcolsep}{0.7pt}
\renewcommand{\arraystretch}{1.10}
\begin{tabular*}{\columnwidth}{@{\extracolsep{\fill}}lrrrrrrrr@{}}
\toprule
 & \multicolumn{4}{c}{\textbf{L2 (m)} $\downarrow$} & \multicolumn{4}{c}{\textbf{BoxCol (\%)} $\downarrow$} \\
\cmidrule(lr){2-5}\cmidrule(l){6-9}
Update & 1s & 2s & 3s & Avg. & 1s & 2s & 3s & Avg. \\
\midrule
Noisy & 0.50 & 1.36 & 2.62 & 1.49\,\rrpos{(0.0\%)} & 0.07 & 0.72 & 3.08 & 1.29\,\rrpos{(0.0\%)} \\
Fixed $\alpha=1$ & 0.50 & 1.34 & 2.59 & 1.48\,\rrpos{(4.2\%)} & 0.07 & 0.62 & 2.94 & 1.21\,\rrpos{(7.9\%)} \\
Fixed $\alpha=4$ & 0.48 & 1.31 & 2.53 & 1.44\,\rrpos{(13.7\%)} & 0.07 & 0.58 & 2.67 & 1.11\,\rrpos{(18.5\%)} \\
Fixed $\alpha=16$ & 0.47 & 1.24 & 2.40 & 1.37\,\rrpos{(33.3\%)} & 0.07 & 0.46 & 2.24 & 0.93\,\rrpos{(37.1\%)} \\
Fixed $\alpha=32$ & 0.46 & 1.22 & 2.36 & 1.35\,\rrpos{(39.2\%)} & 0.07 & 0.46 & 2.10 & 0.88\,\rrpos{(41.7\%)} \\
Fixed $\alpha=64$ & 0.48 & 1.24 & 2.37 & 1.36\,\rrpos{(35.1\%)} & 0.07 & 0.46 & 1.95 & 0.83\,\rrpos{(47.0\%)} \\
\rowcolor{oursbg}
\midrule
\fullrowbg \textbf{Dynamic} & 0.46 & 1.21 & 2.33 & \textbf{1.34}\,\rrpos{(42.3\%)} & 0.07 & 0.42 & 1.97 & \textbf{0.82}\,\rrpos{(47.7\%)} \\
\bottomrule
\end{tabular*}
\end{table}

\begin{table}[tp]
\centering\footnotesize
\caption{\textbf{Comparison with online adaptation methods on UniAD.} }
\label{tab:uniad-comparison}
\setlength{\tabcolsep}{0.7pt}
\renewcommand{\arraystretch}{1.10}
\begin{tabular*}{\columnwidth}{@{\extracolsep{\fill}}lrrrrrrrr@{}}
\toprule
 & \multicolumn{4}{c}{\textbf{L2 (m)} $\downarrow$} & \multicolumn{4}{c}{\textbf{BoxCol (\%)} $\downarrow$} \\
\cmidrule(lr){2-5}\cmidrule(l){6-9}
Method & 1s & 2s & 3s & Avg. & 1s & 2s & 3s & Avg. \\
\midrule
Noisy & 0.60 & 1.29 & 2.25 & 1.38\,{\rrneutral{(0.0\%)}} & 0.81 & 0.83 & 1.23 & 0.95\,{\rrneutral{(0.0\%)}} \\
Tent~\cite{tent} & 0.61 & 1.30 & 2.25 & 1.38\,{\rrneg{(-2.0\%)}} & 0.76 & 0.53 & 1.11 & 0.80\,{\rrpos{(22.3\%)}} \\
SAR~\cite{sar} & 0.55 & 1.19 & 2.12 & 1.29\,{\rrpos{(19.8\%)}} & 0.83 & 0.54 & 1.12 & 0.83\,{\rrpos{(17.2\%)}} \\
PALM~\cite{palm} & 0.59 & 1.28 & 2.23 & 1.36\,{\rrpos{(2.5\%)}} & 0.83 & 0.53 & 1.16 & 0.84\,{\rrpos{(16.4\%)}} \\
CONGA~\cite{conga} & 0.59 & 1.28 & 2.23 & 1.37\,{\rrpos{(2.0\%)}} & 0.76 & 0.53 & 1.12 & 0.80\,{\rrpos{(21.4\%)}} \\
DeYO~\cite{deyo} & 0.55 & 1.20 & 2.12 & 1.29\,{\rrpos{(19.3\%)}} & 0.81 & 0.54 & 1.11 & 0.82\,{\rrpos{(18.9\%)}} \\
\midrule
\rowcolor{oursbg}
\fullrowbg \textbf{Ours} & 0.53 & 1.16 & 2.10 & 1.26\,{\rrpos{(26.1\%)}} & 0.73 & 0.58 & 1.14 & 0.81\,{\rrpos{(19.8\%)}} \\
\bottomrule
\end{tabular*}
\end{table}

\paragraph{Comparison with online adaptation methods.}
We compare with established online adaptation strategies to assess the utility of regulating updates in an end-to-end planner. In Table~\ref{tab:uniad-comparison}, the baselines retain their method-specific objectives, filtering, and optimization rules. Our method achieves the largest L2 recovery while retaining a reduction in BoxCol. Together with the component ablation, these results support update scaling and commitment as useful design choices alongside the adaptation objective and optimizer.

\section{Conclusion}
\label{sec:conclusion}

We presented self-regulated online adaptation for end-to-end driving, which controls both the magnitude and commitment of test-time parameter updates using deployment feedback. The proposed framework combines feedback-calibrated scaling with evidence-guided update commitment, allowing optimizer-proposed parameter updates to be calibrated against the ordinary optimizer step and evaluated against the pre-update model. Experiments across nuScenes and NAVSIM demonstrate improvements in planning performance under diverse distribution shifts, while ablation studies validate the complementary contributions of Scale and Gate. Closed-loop results on Bench2Drive further indicate the potential of using executed ego motion to support online adaptation in interactive driving environments.

\section*{LLM Usage Statement}
The authors used ChatGPT (OpenAI) to assist with language editing and improving the clarity and readability of the manuscript. All AI-assisted suggestions were reviewed and revised by the authors, who take full responsibility for the content of the paper.
{\small

}
\end{document}